\documentclass[10pt, twocolumn]{article}

\usepackage[margin=1in]{geometry}
\usepackage{amsmath,amssymb,amsthm}
\usepackage{graphicx}
\graphicspath{{./}{paper/}}
\usepackage{booktabs}
\usepackage{algorithm}
\usepackage{algpseudocode}
\usepackage[numbers,sort&compress]{natbib}
\usepackage{hyperref}
\hypersetup{
  colorlinks=true,
  linkcolor=blue,
  citecolor=blue,
  urlcolor=blue,
}
\usepackage[capitalize,noabbrev]{cleveref}
\usepackage{float}

\usepackage{xspace}

\newcommand{\shatternet}{\textsc{ShatterNet}\xspace}

\title{ShatterNet: Progress-Dependent Parameter Sharing for Multi-Agent Reinforcement Learning}
\author{
  William Stone, Jayanth Mani, Leo Kozachkov \\
  Brown University
}
\date{\today}

\begin{document}

\maketitle

\begin{abstract}
  Parameter sharing (PS) is widely used in multi-agent reinforcement learning (MARL) for its sample efficiency and stability, but a fully shared policy cannot express the per-agent specialization that the best joint behaviors require. Existing partial sharing schemes recover some specialization, but fix their sharing structure in advance, overlooking the temporal structure of the tradeoff: sharing pays off most early, when learning is volatile and non-stationarity most acute, while specialization matters most late, once a shared policy nears the limits of what it can learn. To capitalize upon this, we propose \shatternet, a progress-dependent PS strategy that starts fully shared and gradually shatters into independent per-agent networks. A convergence signal, derived from how quickly the shared network is still changing, decides when neurons may split into per-agent copies; a per-agent gradient-conflict signal decides which split first. Splits are permanent, so sharing decreases monotonically as training proceeds. Across a range of PS strategies on MaMuJoCo continuous control benchmarks, \shatternet matches or exceeds every baseline, with its clearest gains in environments of intermediate agent heterogeneity.

\end{abstract}

\section{Introduction}
\label{sec:introduction}

\begin{figure}[t]
  \centering
  \includegraphics[width=\columnwidth]{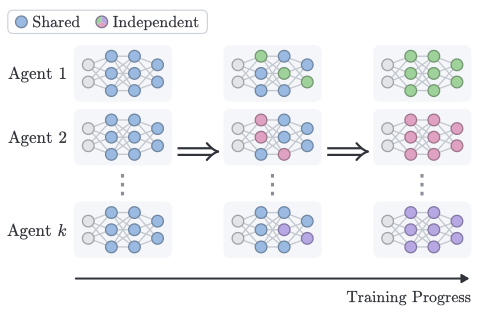}
  \caption{\textbf{Central idea of \shatternet.} Agent networks initially share all parameters with one another. As training progresses, agents' neurons are gradually enabled to split from the shared network until all agents' networks are fully independent.}
  \label{fig:shatternet-idea}
\end{figure}

In recent years, Multi-Agent Reinforcement Learning (MARL) has been shown to be an effective method for controlling robotic agents~\citep{gupta2017cooperative, kurin2020amorpheus, peng2021facmac}. The large, centralized networks required for single agent methods work well for controlling relatively simple robotic systems but scale poorly as the number of system actuators increases; assigning individual actuators or groups of actuators their own controlling network effectively factorizes the problem to limit its complexity, granting MARL an upper hand~\citep{huang2020smp, kurin2020amorpheus, peng2021facmac}. MARL, however, brings its own set of challenges to contend with. Non-stationarity confounds consistent learning, low sample-efficiency slows training, and requiring a distinct controller per agent hampers scalability~\citep{hernandezleal2019survey, papoudakis2019nonstationarity}.

Parameter sharing (PS), a paradigm under which all agents share a common control network, has been introduced to alleviate these pain points, significantly increasing sample-efficiency and scalability and limiting non-stationarity~\citep{tan1993multi, gupta2017cooperative, terry2020parameter}. As a result, PS yields increased stability and speed during training, allowing for reliable convergence to performant solutions in environments of high complexity~\citep{terry2020parameter}. These benefits, though, come at the cost of specialization; full PS is unable to accommodate the cross-agent differences in behavior that lead to the most optimal solutions~\citep{terry2020parameter}.

Several partial or masked PS strategies have been proposed to increase the potential for specialization without losing the benefits of full PS~\citep{christianos2021seps, kim2023snp, li2024adaps, li2024kaleidoscope, qin2025gradps, kim2026prism}. These existing strategies, while effective, neglect to capitalize on the temporal nature of the benefits PS bestows. The bulk of these benefits are imparted during \textit{early} training, when volatility is highest and non-stationarity is felt most acutely. Meanwhile, specialization becomes most relevant in \textit{late} training when a single parameter-shared policy nears convergence while agents with independent policies still have room to fine-tune.

This temporal mismatch motivates \shatternet. \shatternet attempts to have it both ways, reaping the bulk of the rewards of PS by keeping agents fully parameter-shared during early training while indulging in the benefits specialization provides by allowing agents to break away and form independent networks mid-training. Specifically, \shatternet monitors training progress through a parameter-change-based convergence score, which conditions a neuron splitting strategy that allows shared neurons to break off into per-agent networks. Neurons with greater gradient conflict are prioritized by this splitting process. Split neurons never rejoin the shared network, allowing agents' independent networks to grow monotonically with time. Through testing via MaMuJoCo benchmarks, \shatternet is shown to match or exceed the performance of existing PS strategies on problems of continuous control.

Concretely, we contribute an implementation of a novel type of PS strategy, whereby parameter sharing relations between agents are permanently altered as training proceeds to address changing learning needs over time, and empirical validation of this strategy's ability to compete with or outperform existing PS schemes on problems of continuous robotic control.
\section{Background}
\label{sec:background}

\textbf{Dec-POMDPs} \\
We consider the space of problems describable as Decenralized Partially Observable Markov Decision Processes (Dec-POMDPs)~\citep{bernstein2002complexity, oliehoek2016concise}, which are specified via an 8-tuple:
$$
\mathcal{M} = \langle \mathcal{D}, \mathcal{S}, \{\mathcal{A}_i\}_{i \in \mathcal{D}}, T, R, \{\mathcal{O}_i\}_{i \in \mathcal{D}}, O, \gamma \rangle,
$$
$\mathcal{D} = \{1, \dots, n\}$ gives a set of $n$ agents and at any given timestep $t$, $s_t \in \mathcal{S}$ gives global state. Per timestep, agents receive observations $o_{i,t} \in \mathcal{O}_i$ from $O:\mathcal{S} \to \mathcal{O}$ (with joint observation space $\mathcal{O}$ as $\{\mathcal{O}_i\}_{i \in \mathcal{D}}$) and take actions $a_{i,t} \in \mathcal{A}_i$, resulting in a joint action $\mathbf{a}_t \in \mathcal{A}$ (with joint action space $\mathcal{A}$ as $\{\mathcal{A}_i\}_{i \in \mathcal{D}}$). $R:\mathcal{S} \times \mathcal{A} \to \mathbb{R}$ produces the reward resulting from the joint action while the probabilistic transition function $T:\mathcal{S} \times \mathcal{A} \times \mathcal{S} \to [0,1]$ is sampled from to yield $s_{t+1}$. Search for the policy set $\{\pi_{\theta_i}\}_{i \in \mathcal{D}}$ (where $\pi_{\theta_i}:\mathcal{O}_i \to \mathcal{A}_i$ provides agent $i$'s action) that maximizes expected cumulative discounted reward $\mathbb{E}\left[ \sum_{t=0}^{\infty} \gamma^t R(s_t, \mathbf{a}_t)\right]$ with discount factor $\gamma \in [0,1]$ is the objective. \\ \\
\textbf{Parameter Sharing} \\
A solution to a Dec-POMDP is considered to be parameter sharing (PS) if $\theta_i=\theta_j$ for all $i, j \in \mathcal{D}$~\citep{gupta2017cooperative, terry2020parameter}. Similarly, a MARL algorithm is considered fully PS if it enforces this property over its agents' policies. A ``parameter sharing strategy'', on the other hand, may refer to any algorithmic property that intentionally holds some subset of any agent's parameters equivalent to one or more agents' corresponding parameters for some period of time. \\ \\
\textbf{Gradient Conflict} \\
Gradient conflict describes the agreement between multiple gradient updates to a network or network element. First applied in continual learning by Lopez-Paz and Ranzato~\citep{lopezpaz2017gem}, the metric was quickly adopted by researchers in multi-task learning (MTL)~\citep{crawshaw2020survey}, where a single agent attempts to learn multiple tasks.

In PCGrad~\citep{yu2020pcgrad}, one such work, Yu et al. define gradient updates $g_i$ and $g_j$ to be in conflict when:
$$
\cos \phi_{ij} < 0 \textit{ where } \phi_{ij} \textit{ is the angle between } g_i \textit{ and } g_j
$$
PCGrad uses this metric to determine when network-wide gradient updates are in conflict, however, variations of it have been applied on updates of finer granularity, such as neuron-level updates in GradPS~\citep{qin2025gradps} and weight-level updates in GradDrop~\citep{chen2020graddrop}.
\section{Related Work}
\label{sec:related-work}

\textbf{Parameter Sharing Strategies} \\
Parameter sharing was initially explored and shown to be useful in classical, tabular MARL by Tan~\citep{tan1993multi}, and Gupta et al.~\citep{gupta2017cooperative} adapted the concept for modern deep learning. Noting the policy homogeneity issue of full PS, several parameter sharing strategies have been proposed to add back policy specialization. SePS~\citep{christianos2021seps} attempted to do this by clustering agents with roles determined to be similar via a pre-training analysis into PS groups, while SNP~\citep{kim2023snp} made efforts to do the same by carving out per-agent subnetworks in a single, large superset network. AdaPS~\citep{li2024adaps} later combined these two approaches to enjoy the benefits of role-based grouping and subnetwork pruning concurrently. Kaleidoscope~\citep{li2024kaleidoscope} employed per-agent weight masks over a shared network while Prism~\citep{kim2026prism} factored a shared network via singular value decomposition and allowed agents to specialize the singular values of the system, both approaches adding a small number of per-agent parameters in pursuit of specialization without sacrificing resource-efficiency. GradPS~\citep{qin2025gradps} found heavily conflicted, ``futile'' neurons and allowed agents to form low-conflict subgroups with clones of these neurons, a method this work builds directly on top of. Unlike previous work, \shatternet uses a method reactive to a convergence-tracking metric to time alterations to sharing dynamics and while GradPS clones neurons, no previous work explores allowing agents to create nearly or fully independent networks.

\section{Progress-Dependent Parameter Sharing}
\label{sec:method}

\begin{figure*}[t]
    \centering
    \includegraphics[width=\textwidth]{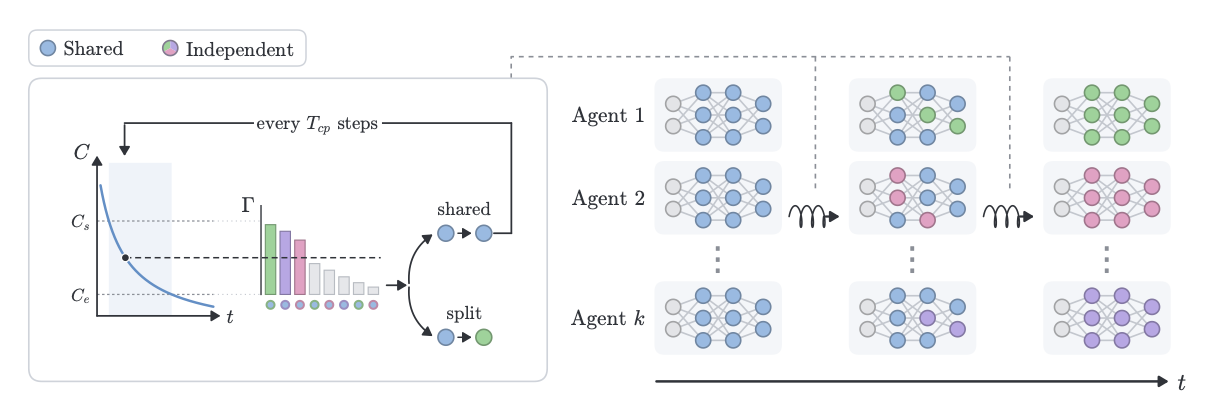}
    \caption{\textbf{\shatternet Overview.} Agents are initialized with shared parameters. As training progresses, the loop on the left runs repeatedly (as the helical arrow indicates), checking the current $C$ score, thresholding against $\Gamma$'s range, and splitting agent-neuron pairs accordingly. Not pictured are the effects of the rate hyperparameter, which set a limit on the amount of agent-neuron pairs allowed to split at any checkpoint, and of the split cap hyperaparameter, which limits the total number of agent-neuron pairs allowed to split.}
    \label{fig:shatternet-overview}
\end{figure*}

In this section, we outline \shatternet, a parameter sharing strategy designed to capitalize on the upsides of both full PS and full independence by splitting a shared network's neurons into per-agent clones as training progresses. \Cref{subsec:progress-tracking,subsec:agent-neuron-conflict} motivate and explain $C$-score and agent-neuron conflict, the measures used to control the neuron splitting process. \Cref{subsec:shatternet} describes how these measures in addition to a handful of hyperparameters come together to carry out \shatternet's splitting procedure.

\subsection{Progress Tracking}
\label{subsec:progress-tracking}
To determine the time and rate by which we allow shared neurons to split into per-agent clones, we track the rate by which all still-shared neurons continue to learn. As this rate decreases, the shared part of a network approaches the limits of what it can learn while still shared, allowing this measure to serve well as a scheduler for neuron splitting.

Specifically, we track relative parameter change over a fixed window of time: $||\Delta\theta||/||\theta||$. This measure has precedent in the optimization literature, where the ratio of update magnitude to parameter magnitude is studied as a network's effective learning rate~\citep{vanlaarhoven2017, hoffer2018norm, li2020exponential}.
The normalizing $||\theta||$ term is included to counteract the inflation in parameter size over time typical to RL~\citep{lyle2024disentangling}, which can make raw $||\Delta\theta||$ grow over time while the real impact of this change shrinks.

We implement this metric as $C$, where $T_C$ is the period over which parameter change is measured and $k$ is a cosmetic scaling constant:
$$
C \equiv k\frac{||\theta_{t} - \theta_{t-T_C}||}{T_C||\theta_t||}.
$$
We choose to measure relative parameter change over a window $T_C$ instead of over a single timestep like previous literature~\citep{vanlaarhoven2017, hoffer2018norm, li2020exponential} to better examine directed parameter change as opposed to random parameter movement. Additionally, to provide a smoother, more monotonic signal, we track an exponential moving average (EMA) of $C$ snapshots. Snapshots are taken every $T_{cp}$ (checkpoint period) steps, and each score compares the current snapshot against the one taken $T_C$ earlier.

\subsection{Agent-Neuron Conflict}
\label{subsec:agent-neuron-conflict}
While $C$ acts as the governing valve over the time and rate of neuron splitting, agent-neuron conflict (ANC) determines which neurons are given splitting priority. Abstractly, we measure how much a given agent disagrees with the direction of a given shared neuron's gradient update and prioritize splitting agent-neuron pairs with the greatest such disagreement.

In practice, this boils down to an application of PCGrad's~\citep{yu2020pcgrad} definition of gradient conflict at the neuron level, with a couple of minor adjustments. Defining $\phi_{k,j}$ as agent $k$'s update to neuron $j$, we measure the directional disagreement of $\phi_{k,j}$ and the mean of all $\phi_{i,j}$ where $i \neq k$ (the leave-one-out, or LOO, mean) via cosine similarity. While inspired by GradPS's neuron gradient conflict metric~\citep{qin2025gradps}, our measure computes a value per agent per neuron (rather than simply per neuron) and uses cosine similarity between gradient vectors (rather than sign agreement between scalar gradient probes) among other differences.

Concretely, we define $\psi_{k,j}$ as the raw directional disagreement of agent $k$ on neuron $j$, with number of agents $N$ and numerical stability constant $\epsilon > 0$:
$$
\psi_{k,j} \equiv \frac{\langle \phi_{k,j}, \text{loo-mean} \rangle}{||\phi_{k,j}||\cdot ||\text{loo-mean}|| + \epsilon},$$ $$
\textit{where } \text{loo-mean}\equiv\frac{\sum\limits_{i \neq k}^N \phi_{i,j}}{N-1}
.$$
$\psi$ works well as a signal for split prioritization for healthy neurons, but the phenomenon of dead neurons, neurons that the network has stopped using and that receive near-zero gradient updates~\citep{sokar2023dormant}, confounds the measure. Updates these neurons receive are little more than numerical noise, and high dimensional random vectors are statistically biased towards orthogonality, yielding $\psi$ values near $0$. This middle-of-the-pack value prioritizes splitting dead neurons, for which splitting is unlikely to help any agent, above some live neurons, so we employ a gradient magnitude gate to lower the conflict scores of dead neurons.

With this gradient magnitude gate and a cosmetic remapping of $\psi$ to $[0,1]$, a final ANC score is given by $\Gamma$, with gradient magnitude floor $f$:
$$
\Gamma_{k,j} \equiv\frac{1}{2}(1-\psi_{k,j})\cdot \text{min}(1,\frac{||\phi_{k,j}||}{f}).
$$
$\Gamma$ gives the ANC score for a single update; we track an EMA of this score over a window of updates to provide a more consistent signal.

\subsection{\shatternet}
\label{subsec:shatternet}
With $C$ and $\Gamma$, \shatternet gradually splits neurons from the shared policy network into per-agent copies, increasingly granting agents independence to specialize as training progresses. While GradPS~\citep{qin2025gradps} also clones neurons to allow them to learn separately, GradPS clones them for subgroups of agents and allows these split neurons to eventually recombine, whereas we take a more aggressive approach, allowing each agent to clone neurons on their own with no mechanism for recombination.

At the onset of training, all agents remain fully parameter sharing throughout an early training window. Neuron splitting only begins once a $C$-score threshold, $C_s$, is reached, indicating an end to rapid parameter change and the emergence of steady learning.

Linearly mapping the ANC score range ($[0,1]$) to the interval $[C_e, C_s]$, where $C_e$ is a $C$-score less than $C_s$, gives a mechanism by which splitting eligibility is determined for agent-neuron pairs. Any agent-neuron pair with an ANC score greater than or equal to the value the current $C$-score maps to under this mapping is eligible to shatter.

Not all eligible agent-neuron pairs, however, are permitted to split at any given split checkpoint. A rate hyperparameter determines the maximum percentage of each agent's neurons that may split per checkpoint (applied per agent). If there exist more eligible agent-neuron pairs than the rate parameter permits to split, the pairs with the highest ANC scores are prioritized.

Splitting continues until the number of split agent-neuron pairs meets the maximum amount allowed, as determined by a hyperparameter. Once this condition is met, the sharing across agents is at its most minimal, granting them their maximal ability to specialize as late training is entered. The hyperparameter values we used for all of our experiments (unless otherwise indicated) are listed in \Cref{app:shatternet-hparams}.
\section{Experiments}
\label{sec:experiments}

\begin{figure*}[t]
    \centering
    \includegraphics[width=\textwidth]{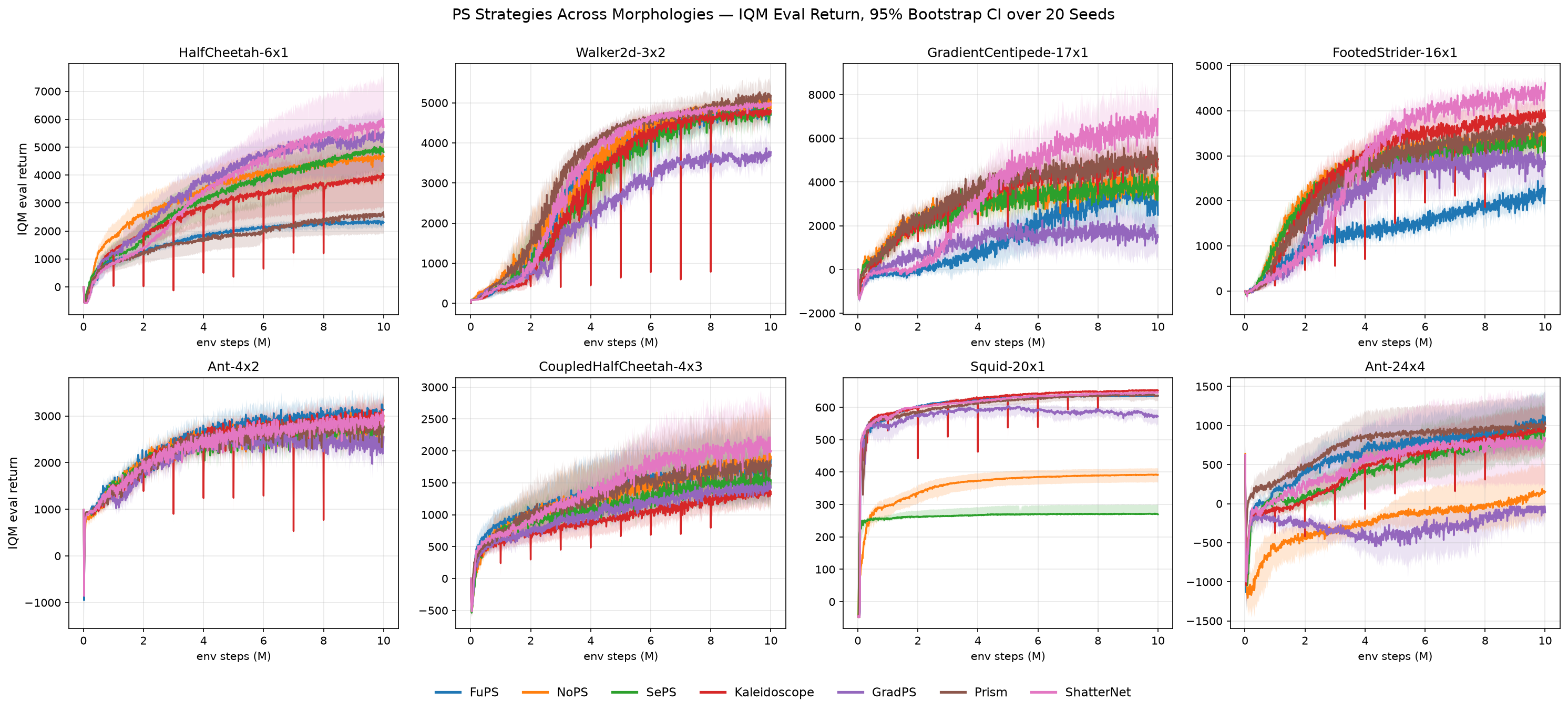}
    \caption{\textbf{Parameter-sharing strategies across the eight-environment
    MaMuJoCo suite.} Each panel plots
    the interquartile mean (IQM) of the greedy evaluation return against
    environment steps for the seven strategies of \Cref{sec:experiments};
    shaded bands are $95\%$ percentile bootstrap confidence intervals computed
    pointwise with seeds as the resampling unit.}
    \label{fig:main-panel}
\end{figure*}

Here, we evaluate \shatternet on a collection of continuous control benchmarks and analyze the features of its environment and implementation that impact its performance. First, we conduct a comparative study over a diverse set of environments to determine how \shatternet stacks up against other PS strategies in this problem domain. Second, we discuss \shatternet's reactivity to the environment feature we believe is most critical to understanding \shatternet's relative performance: agent heterogeneity. Lastly, we conduct ablation studies to understand the sensitivity of \shatternet's performance to its parameters.

\subsection{Experimental Setup}
\label{subsec:setup}

\textbf{Environment:} We conduct our experiments via the MaMuJoCo continuous control benchmark suite~\citep{gymnasium_robotics}. We implement \shatternet and the baseline strategies we compare against on top of MATD3~\citep{ackermann2019matd3, fujimoto2018td3}, as is standard practice for benchmarking PS strategies in continuous environments~\citep{li2024kaleidoscope, kim2026prism}.\footnote{Our implementation of MATD3, however, differs slightly from preceding works'. An explanation of our implementation and this difference is given in \Cref{app:matd3}.} Our test suite was selected for diversity over agent count and agent heterogeneity (the variability in strength, form, and function between agents in an environment). We report the interquartile mean (IQM)~\citep{agarwal2021precipice} of each strategy's performance with 95\% bootstrap confidence intervals over 20 random seeds, a sizeable increase in seed count over previous works which we believe is requisite due to high seed variability. A clarification on our MATD3 implementation is available in \Cref{app:matd3}.\\ \\
\textbf{Custom Environments:} While there exist 11 standard MaMuJoCo environments, we found this standard set lacking in sufficient high-agent-count environments. To fill this gap, we constructed and tested on a handful of custom environments. See \Cref{app:envs} for descriptions of these environments. \\ \\
\textbf{Baselines:} We compare \shatternet's performance against six baseline PS strategies: FuPS, NoPS, SePS~\citep{christianos2021seps}, Kaleidoscope~\citep{li2024kaleidoscope}, GradPS~\citep{qin2025gradps}, and Prism~\citep{kim2026prism}. Descriptions and hyperparameter tables of each strategy are given in \Cref{app:baselines}.

\subsection{Performance Evaluation}
\label{subsec:performance}

\begin{figure*}[t]
    \centering
    \includegraphics[width=\textwidth]{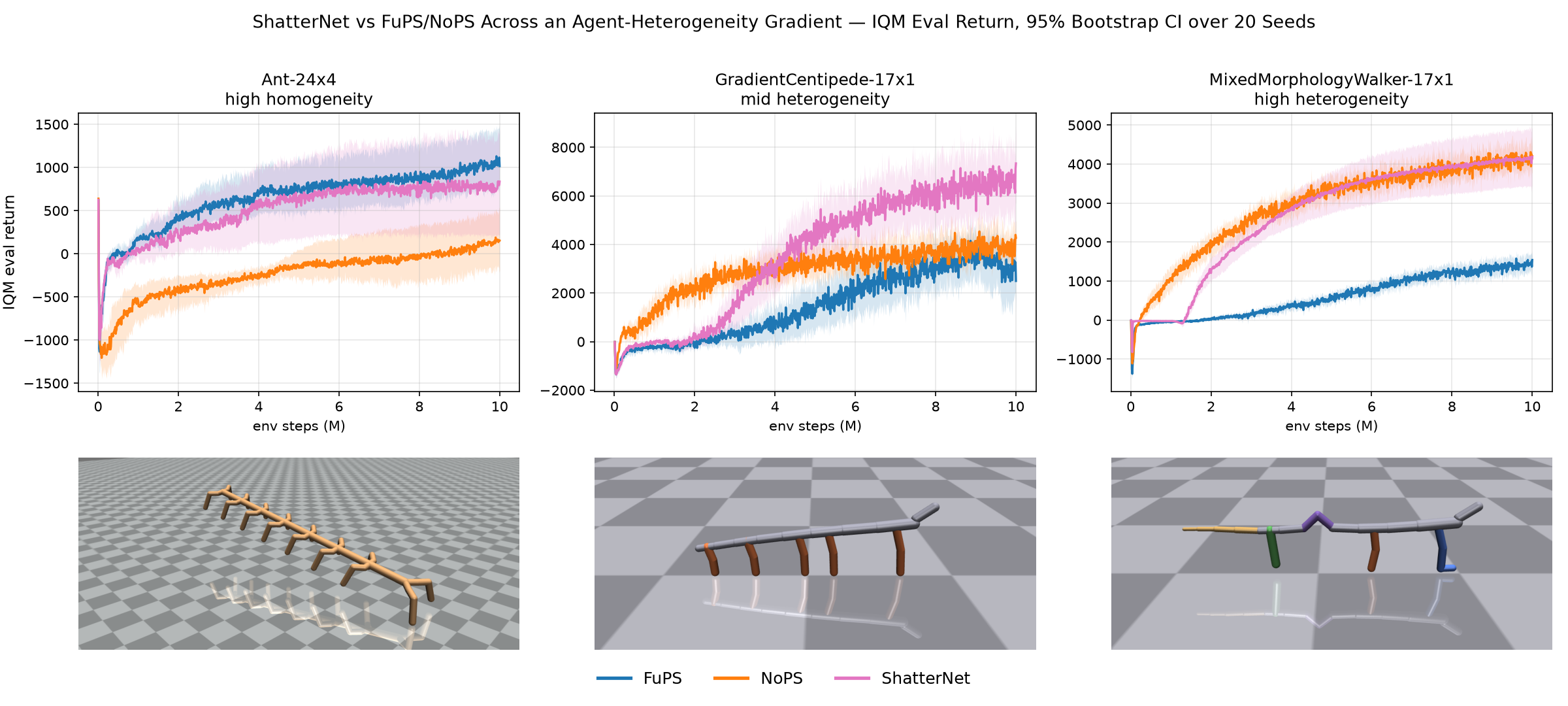}
    \caption{\textbf{\shatternet, FuPS, and NoPS performance in environments across a range of agent-heterogeneity.}
    This comparison over these environments (Ant-24x4, whose legs are homogeneous,
    GradientCentipede-17x1, whose agents differ smoothly in geometry and strength, and MixedMorphologyWalker-17x1, whose agents differ
    structurally) help elucidate what brings about \shatternet's success. An image of Ant-8x4 is pictured here instead of Ant-24x4 due to Ant-24x4's excessive length.}
    \label{fig:heterogeneity}
\end{figure*}

Our examination of \shatternet's performance against baseline PS strategies is illustrated in \Cref{fig:main-panel}. Our results demonstrate that \shatternet performs on par with or better than the baseline strategies on all test environments.

With our eight selected environments, we can consider four categories of environments: heterogeneous low agent count (HalfCheetah-6x1, Walker2d-3x2), heterogeneous high agent count (GradientCentipede-17x1, FootedStrider-16x1), homogeneous low agent count (Ant-4x2, CoupledHalfCheetah-4x3), and homogeneous high agent count (Squid-20x1, Ant-24x4). Comparing the low agent count environments to the high agent count ones, it appears that lower agent counts bring about less spread between strategies, with most strategies' performance across 20 seeds too similar to statistically distinguish (the exception being HalfCheetah-6x1), while higher agent counts produce more performance diversity.

Comparing the heterogeneous environments to the homogeneous ones, however, is more interesting. While \shatternet is unable to separate itself from the pack in any of the homogeneous environments, it is able to distinguish itself in three of the four heterogeneous ones.

\subsection{Impact of Agent Heterogeneity}
\label{subsec:heterogeneity-impact}

\begin{figure*}[t]
    \centering
    \includegraphics[width=\textwidth]{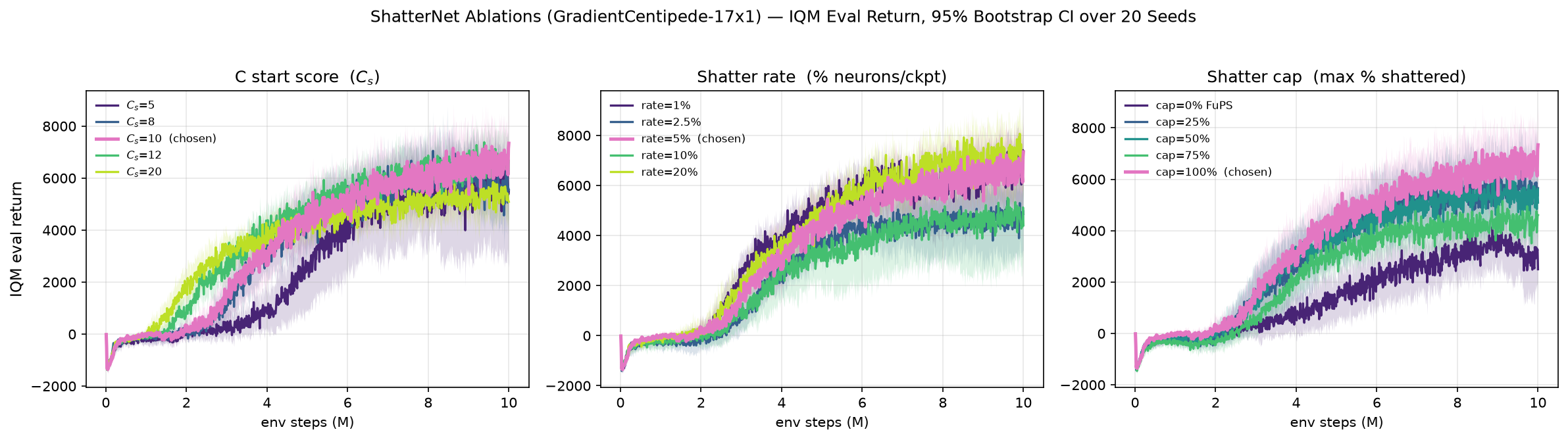}
    \caption{\textbf{\shatternet performance on GradientCentipede-17x1 across variations of three hyperparameters.} The trends these graphs reflect demonstrate that \shatternet is largely insensitive to moderate changes to these parameters.}
    \label{fig:ablation}
\end{figure*}

The effect of agent heterogeneity on \shatternet's performance can be understood most easily by examining the behavior of FuPS and NoPS on environments of varying agent heterogeneity.

\Cref{fig:heterogeneity} illustrates the performance of FuPS, NoPS, and \shatternet on three environments of increasing heterogeneity. Ant-24x4 consists of a rigid spine and fully homogenous legs, GradientCentipede-17x1's legs all contain a hip and a knee joint but differ by length and power (the agent also has similarly varied spine joints), and MixedMorphologyWalker-17x1 consists of entirely asymmetric legs and spinal components. 

In the homogeneous extreme (Ant-24x4), FuPS's sample efficiency and inherent coordination allow it to comfortably outperform NoPS. Here, \shatternet's fully parameter-shared training start allows it to follow FuPS's successful early trajectory, lifting it onto the same performance track. Its later fracturing has a limited effect on its ensuing performance trajectory; specialization is unable to provide further gains, but the strength of \shatternet's parameter-shared initialization prevents its later growth from stalling like NoPS's. In the heterogeneous extreme (MixedMorphologyWalker-17x1), NoPS's ability to specialize allows it to comfortably outperform FuPS. \shatternet's shared start constrains it to FuPS's unsuccessful early trajectory, but \shatternet's later specialization allows it to make up its lost ground, ending with performance equivalent to NoPS.

With GradientCentipede, sitting at a point between these two extremes on the heterogeneity axis, \shatternet is able to break away from both FuPS and NoPS, handily outperforming both strategies. Notably, FuPS, and \shatternet by extension, performs much worse than NoPS at the start of training. NoPS's growth, however, slows to a crawl after its initial burst, and \shatternet's delayed specialization-fueled performance jump outpaces this crawl. This same pattern is echoed in environments with similar levels of agent heterogeneity (HalfCheetah-6x1 and FootedStrider-16x1). This suggests that while \shatternet exhibits middling growth during early training in such environments, the behavioral stability and coordination that parameter sharing provides then sets up a fertile basis to learn on top of as the parameter sharing constraint is eased.

\subsection{Ablation Studies}
\label{subsec:ablations}

We performed ablation studies on three of \shatternet's key parameters to determine their effects on the strategy's performance: $C_s$ ($C$-score threshold to begin splitting), $R$ (maximum split rate), and $P_{\max}$ (maximum percentage of total agent-neuron pairs allowed to split).\footnote{See  \Cref{app:shatternet-hparams} for more details on \shatternet hyperparameters.} We chose to perform these studies on GradientCentipede-17x1 given the environment's reasonable cross-seed stability and \shatternet's strong relative performance on it.

These studies reveal \shatternet is generally flexible with respect to all three studied parameters. 

In the $C_s$ study, \shatternet predictably experiences its performance jump later as $C_s$ decreases, given the greater span of training time needed before agent-neuron splitting begins. However, end-training performance hits near the same value across all tested $C_s$ values (with perhaps a small increase away from the extremes of 20 and 5), indicating that precision with respect to the exact timing of the split does not greatly impact training success. 

The maximal split rate ($R$) study produced a similar takeaway. $1\%$, $5\%$, and $20\%$ yield nearly identical training trajectories \footnote{Given this, it seems likely that the relatively poor performance of the $2.5\%$ and $10\%$ bands can be mostly blamed on seed variance.}, indicating both that abrupt shattering does not greatly destabilize learning and that sufficient specialization is still realizable even with gradual shattering.

Finally, the split cap ($P_{\text{max}}$) study reveals that the relative performance gains rendered by splitting further agent-neuron pairs after the first $25\%$ are small. While $100\%$ splitting wins out, \shatternet is still able to perform nearly as well with only $25\%$ splitting, its trajectory ending well above $0\%$'s upper CI band. This implies that in cases where resource usage is a concern, \shatternet with a low split cap may be able to exhibit near peak performance at a fraction of the per-agent parameter clones.  
\section{Conclusion and Future Work}
\label{sec:conclusion}

In this work, we investigated a novel parameter sharing strategy adaptive to training progress. We discussed the relative advantages of full parameter sharing and no parameter sharing and postulated that properly bridging the approaches over the course of training could capitalize on both strategies' strengths. We designed \shatternet, a strategy to perform this bridging, adapting effective learning rate and gradient conflict to optimally control it. Finally, we tested this strategy against several baselines across a diverse set of continuous control environments and demonstrated that it performs best in environments with medium agent heterogeneity.

While this work established \shatternet's efficacy at solving problems of multi-agent continuous control, there remains much to be explored within the realm of progress-dependent parameter sharing more broadly. This work only tests \shatternet in a continuous setting; testing the strategy in discrete settings would be valuable to establish its cross-domain generality. Additionally, while \shatternet presents a progress-dependent parameter sharing approach bridging FuPS and NoPS, one could imagine adapting this approach to bridge other existing PS strategies (Prism and NoPS or FuPS and GradPS, for example) or create entirely new progressions, building on top of the groundwork \shatternet lays.

\section{AI Usage Disclosure}
\label{sec:ai-disclosure}

During preparation of this work, use of artificial intelligence (Claude Opus 4.8-5.5 and Fable 5.1 by Anthropic) was employed for software engineering tasks in the development of \shatternet, figure generation scripts, and supplementary code. The same was employed to assist in constructing the abstract and appendix sections of this manuscript (though not the main sections) and in generation of the two system graphics. The authors manually checked over all outputs, editing and iterating on them until satisfactory, and assume full responsibility over them.

\bibliographystyle{plainnat}
\bibliography{references}

\appendix
\section{Base Architecture}
\label{app:matd3}

\subsection{Our MATD3 implementation}

Our base is MATD3: MADDPG-style multi-agent TD3 with all three TD3 mechanisms:
clipped double-$Q$ (minimum over the critic pair when forming the target), target
policy smoothing (\(\text{clip}(\mathcal{N}(0,\sigma_{\text{policy}}\cdot
\text{scale}), \pm c\cdot\text{scale})\) added to target actions), and delayed
policy updates (\texttt{policy\_freq}~$=2$). A single shared centralized twin
critic scores the whole team under a shared team reward, and each agent has its
own actor over its local observation slice.

The actor is a per-agent MLP,
\([\,o_i\,] \rightarrow 256 \rightarrow 256 \rightarrow \tanh \rightarrow
\text{action scale}\), with ReLU hidden activations, no layer normalization and
no gradient clipping. Full parameter sharing (FuPS) is one such head aliased $N$
times; no sharing (NoPS) instantiates $N$ heads. The critic is a single
centralized MLP,
\([\,\text{stacked agent observations},\ \text{joint action}\,] \rightarrow 256
\rightarrow 256 \rightarrow 1\), producing a scalar team $Q$, and is always
shared; every parameter-sharing strategy in this paper varies only the actor.

Hyperparameters are listed in \Cref{tab:matd3-hparams}.

\begin{table}[t]
\centering
\small
\caption{MATD3 hyperparameter selection}
\label{tab:matd3-hparams}
\begin{tabular}{@{}ll@{}}
\toprule
Hyperparameter & Value \\
\midrule
Actor learning rate            & $5\times10^{-4}$ \\
Critic learning rate           & $1\times10^{-3}$ \\
Optimizer                      & Adam \\
Hidden sizes (actor, critic)   & $[256, 256]$ \\
Batch size                     & 1000 \\
Replay buffer                  & $10^{6}$ \\
Discount $\gamma$              & 0.99 \\
Polyak $\tau$                  & 0.005 \\
Target policy noise / clip     & 0.2 / 0.5 ($\times$ action scale) \\
Policy delay                   & 2 \\
Exploration noise              & 0.1 ($\times$ action scale) \\
$n$-step return                & 5 \\
Critics                        & 2 \\
Warmup (random) steps          & 10{,}000 \\
Train interval / updates       & 50 env steps / 1 update \\
Gradient clipping              & off \\
Observation normalization      & off \\
Actor-update scheme            & \texttt{ma\_joint} \\
Episode limit                  & 1000 \\
Total env steps                & $10^{7}$ \\
\bottomrule
\end{tabular}
\end{table}

\subsection{Differences from the HARL implementation}

Kaleidoscope and Prism benchmark their parameter-sharing mechanisms on an
algorithm they call MATD3, which is in fact the \textsc{HARL} library's
\texttt{MATD3(HATD3(HADDPG))} variant together with its off-policy multi-agent
runner, not textbook MATD3. Prism releases no code but adopts Kaleidoscope's
configuration, so Kaleidoscope's \textsc{HARL} fork is the authoritative
reference for both, and we audited our pipeline against its vendored code and
tuned configs. \Cref{tab:fidelity} enumerates the material deviations; Prism-side
claims are inferred from the shared \textsc{HARL} lineage rather than verified
against Prism's own implementation.

\begin{table*}[t]
\centering
\footnotesize
\caption{Deviations of our MATD3 pipeline from the setups Kaleidoscope and Prism
ran. ``Theirs'' = Kaleidoscope's vendored code and tuned configs plus Prism's
reported tables.}
\label{tab:fidelity}
\begin{tabular}{@{}lp{0.14\textwidth}p{0.24\textwidth}p{0.20\textwidth}p{0.24\textwidth}@{}}
\toprule
\# & Area & Theirs & Ours & Rationale \\
\midrule
D1 & Environment version &
     MaMuJoCo fork over Gym \texttt{-v2} envs (\texttt{mujoco-py}, old engine) &
     Gymnasium-Robotics \texttt{mamujoco\_v1} over \texttt{-v5} envs &
     N/A (newer versions)\\
D2 & Actor observations &
     Full global observation plus one-hot agent ID, vector-normalized
     (\texttt{agent\_obsk:\,0} is dead code) &
     True \texttt{agent\_obsk}$=0$ local slices; no agent ID; no normalization &
     Per-agent observation separation is what makes a
     parameter-sharing study meaningful; we break symmetry through observation
     content, not a one-hot ID. \\
D3 & Critic state input &
     Full single-agent observation, vector-normalized, replicated per agent &
     Concatenation of per-agent (padded) local slices, unnormalized &
     Follows from D2's local-observation choice. \\
D4 & $n$-step horizon &
     Prism's table: 5. Kaleidoscope's configs: per-environment (5--25) &
     Flat $n$-step $=5$ &
     Reduce per-environment tuning. \\
D5 & Critic ensemble &
     Table value 5, realized as Kaleidoscope's masked ensemble &
     2 independent twin critics &
     More than 2 is unnecessary and raises compute time. \\
D6 & Evaluation protocol &
     40 episodes/point; 5-seed IQM curves &
     5 episodes/point; 20 seeds &
     Seed variability is high in MaMuJoCo environments; 5 seeds felt too low to draw conclusions from. \\
D7 & Actor-update granularity &
     \textsc{HARL} MA runner: one optimizer step \emph{per agent} &
     $N$ per-agent losses summed into one backward and one
     Adam step &
     \shatternet needs a joint backward for consensus \\
\bottomrule
\end{tabular}
\end{table*}

\section{Environment Descriptions}
\label{app:envs}

All environments are MaMuJoCo scenarios evaluated at \texttt{agent\_obsk}$=0$,
so each agent observes only the joints it controls plus the body's global
(root) node. Where native per-agent observation widths differ, slices are
zero-padded to $F_{\max}$ so that a shared actor can consume them.

\subsection{Standard scenarios}

\Cref{tab:std-envs} summarizes every body we use, both stock MaMuJoCo
scenarios and the four custom environments introduced in \Cref{sec:custom-envs}.
Walker2d-3x2 and Coupled-HalfCheetah-4x3 are stock bodies under
\emph{non-default} agent factorizations that MaMuJoCo does not ship; they are
constructed in our environment wrapper from the shipped partitionings.

\begin{table*}[t]
\centering
\footnotesize
\caption{Environments used in this paper: stock MaMuJoCo scenarios (top) and the
custom bodies of \Cref{sec:custom-envs} (bottom).}
\label{tab:std-envs}
\begin{tabular}{@{}llp{0.23\textwidth}p{0.30\textwidth}@{}}
\toprule
Scenario & Agents $\times$ joints & Decomposition & Notes \\
\midrule
HalfCheetah-6x1 & $6\times1$ &
  One agent per actuated joint &
  Stock; limbs differ in geometry/gear (heterogeneous, low agent count). \\
Walker2d-3x2 & $3\times2$ &
  One agent per symmetric left/right joint pair &
  Non-default factorization built from the shipped \texttt{2x3}. \\
Ant-4x2 & $4\times2$ &
  One agent per leg (hip + ankle) &
  Stock; legs geometrically identical (homogeneous, low agent count). \\
Coupled-HalfCheetah-4x3 & $4\times3$ &
  Two tendon-linked cheetahs; one agent per leg &
  Non-default factorization (ships only \texttt{1p1}); widths $(22,16,22,16)$
  padded to 22. \\
Ant-24x4 & $24\times4$ &
  One agent per segment of a 24-segment ant, where each segment contains two legs of two joints &
  Procedurally generated (\texttt{ManySegmentAnt}); \texttt{ctrl\_cost\_weight}
  rescaled to $1/24$ so control cost does not grow with segment count. \\
\midrule
GradientCentipede-17x1 & $17\times1$ &
  10 leg joints + 7 spine hinges on an 8-segment tapering chain &
  Custom; joints vary smoothly in scale/gear/range (smooth heterogeneity). \\
Mixed-Morphology-Walker-17x1 & $17\times1$ &
  17 single-joint agents spanning 7 distinct joint archetypes &
  Custom; agents differ structurally, not just in scale (discrete
  heterogeneity). \\
FootedStrider-16x1 & $16\times1$ &
  One agent per joint of eight two-DOF stick legs &
  Custom (Ant-v5 base); crossed strength gradients make front legs hip-powered
  and back legs foot-powered (structural heterogeneity). \\
Squid-20x1 & $20\times1$ &
  One agent per joint of ten two-joint tentacles &
  Custom fluid swimmer; identical tentacles (homogeneous). Clipped forward
  reward $+$ stillness penalty defeats the FuPS freeze trap. \\
\bottomrule
\end{tabular}
\end{table*}

\subsection{Custom environments}
\label{sec:custom-envs}

\begin{figure}[t]
\centering
\includegraphics[width=\linewidth]{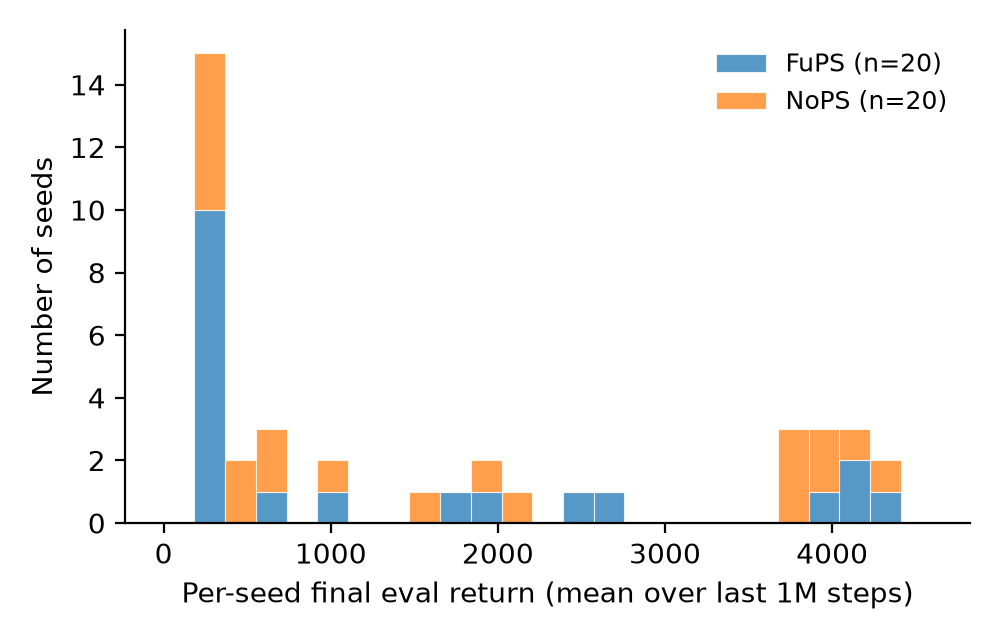}
\caption{Humanoid-17x1 per-seed final returns on FuPS and NoPS, illustrating a take-off/stuck bimodality. Both strategies populate both
clusters, indicating the bimodality is a property of the environment rather than of the
sharing strategy.}
\label{fig:humanoid-bimodality}
\end{figure}

\begin{figure}[t]
\centering
\includegraphics[width=\linewidth]{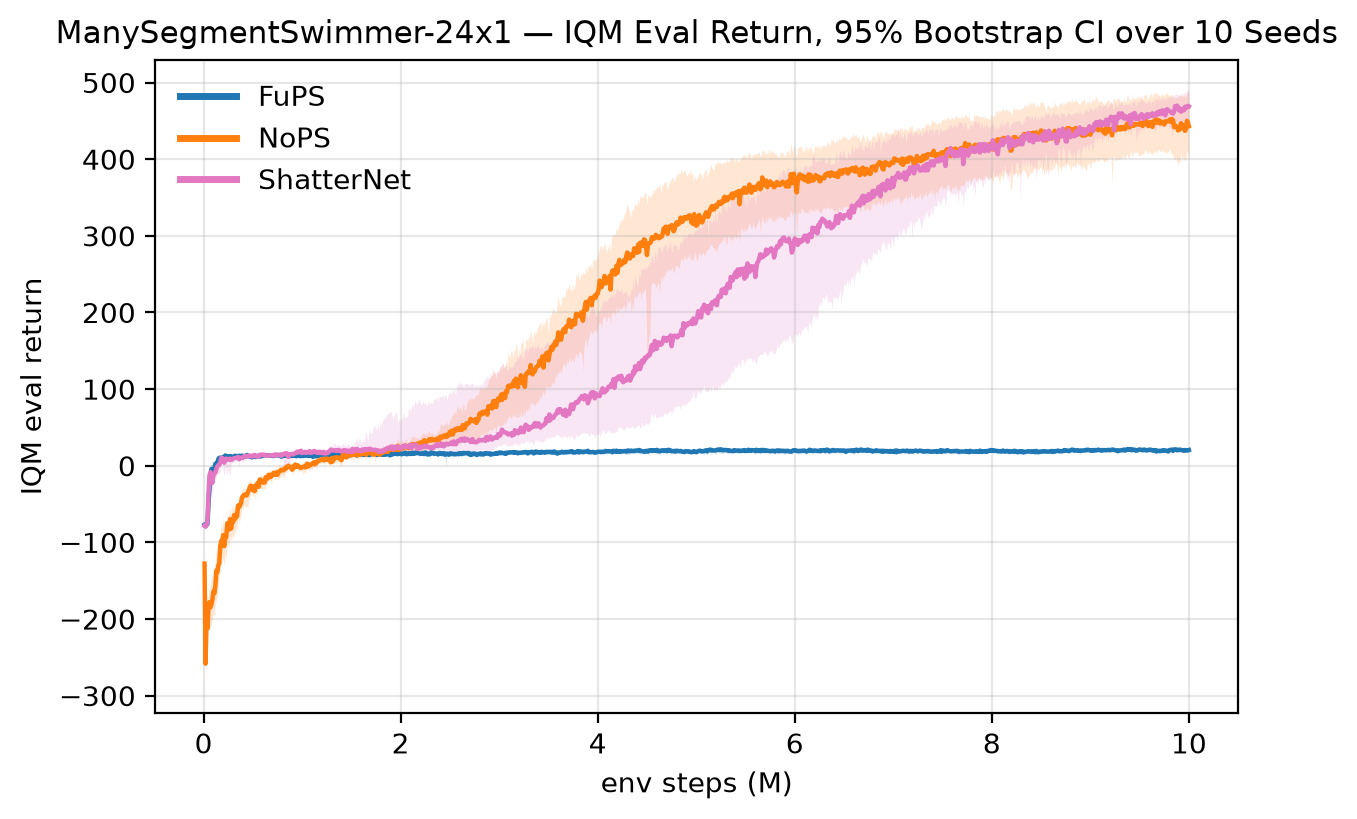}
\caption{ManySegmentSwimmer-24x1 eval returns (IQM, 95\% bootstrap CI over seeds).
FuPS freezes in place while NoPS and \shatternet both learn to swim and finish
statistically tied.}
\label{fig:swimmer-eval}
\end{figure}

Early experimentation on stock MaMuJoCo scenarios showed that differences between
PS strategies are hard to resolve at small agent counts. The standard set offers
only four high-agent-count bodies: Humanoid, Humanoid Standup, ManySegmentSwimmer,
and ManySegmentAnt. The two Humanoid bodies (up to 17 agents) were our initial
candidates for a heterogeneous, high-agent-count environment, while
ManySegmentSwimmer and ManySegmentAnt (agent count set by the number of segments)
were candidates for a homogeneous one.

The Humanoid body, however, suffers from an issue that makes its results hard to
interpret: strong bimodality. On Humanoid-17x1 (\Cref{fig:humanoid-bimodality}),
seeds either ``take off'' into a locomoting gait ($\sim$4000 return) or stay
``stuck'' near the initial pose ($\sim$250), with little mass in between. Which
cluster a seed lands in has little to do with its parameter sharing (FuPS and NoPS
split across the two clusters alike), so we set the Humanoid bodies aside.

We set aside ManySegmentSwimmer for a different reason: the FuPS freeze trap.
When positive reward is hard to come by early on, agents can ``freeze,'' stopping
action altogether to avoid incurring penalties; under FuPS all agents freeze
simultaneously and learning halts entirely. ManySegmentSwimmer is a body in which
this is particularly acute. As \Cref{fig:swimmer-eval} shows, FuPS collapses to a
frozen policy while NoPS and \shatternet both learn to swim. \shatternet recovers,
but we chose to study it on homogeneous bodies where the freeze pathology is less
dominant, so that FuPS is a genuine competitor rather than a degenerate one.

To obtain high-agent-count bodies that avoid the Humanoid and Swimmer pathologies
above, we built four custom bodies, each generated parametrically from a
compact body specification with one agent per actuated joint. GradientCentipede and
Mixed-Morphology-Walker are planar chains run through a \texttt{HalfCheetah-v5}
subclass, so HalfCheetah's reward and observation semantics carry over exactly.
FootedStrider reuses Ant-v5 locomotion mechanics, and Squid is a fluid swimmer.
In every case the per-joint agent factorization is derived from the compiled MuJoCo model. Each body is rendered above its description below.

\begin{figure}[H]
\centering
\includegraphics[width=\linewidth]{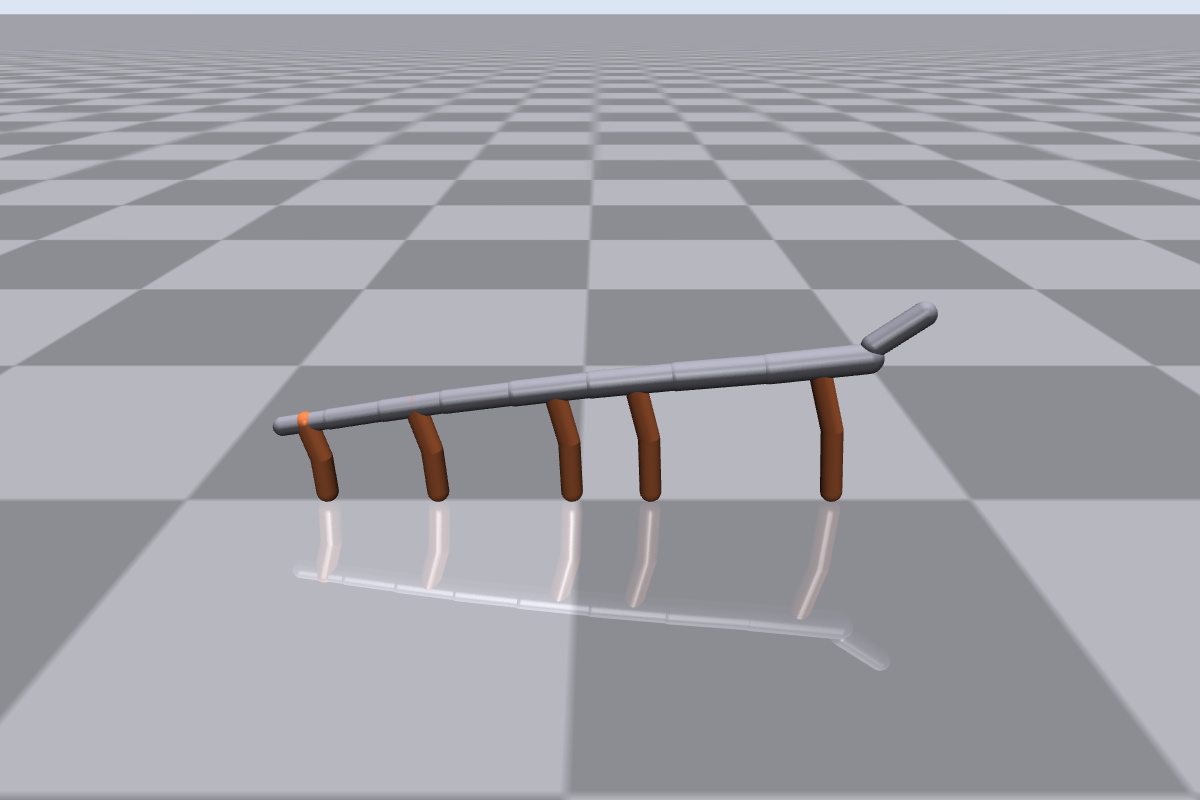}
\caption{Render of GradientCentipede-17x1.}
\label{fig:render-gc}
\end{figure}

\paragraph{GradientCentipede-17x1.} Eight body segments tapering from
$0.40$\,m to $0.20$\,m, with two-joint legs on segments $0,2,3,5,7$ and an
actuated spine hinge between consecutive segments: $10$ leg joints plus $7$
spine hinges gives $17$ single-joint agents. Every joint differs smoothly in
geometry, gear and range (leg scale $1.0 \rightarrow 0.55$, leg gear
$120 \rightarrow 66$, spine range $\pm20^{\circ} \rightarrow \pm45^{\circ}$,
spine gear $110 \rightarrow 50$), so no two agents are identical, yet all legs
share one structure.

\begin{figure}[H]
\centering
\includegraphics[width=\linewidth]{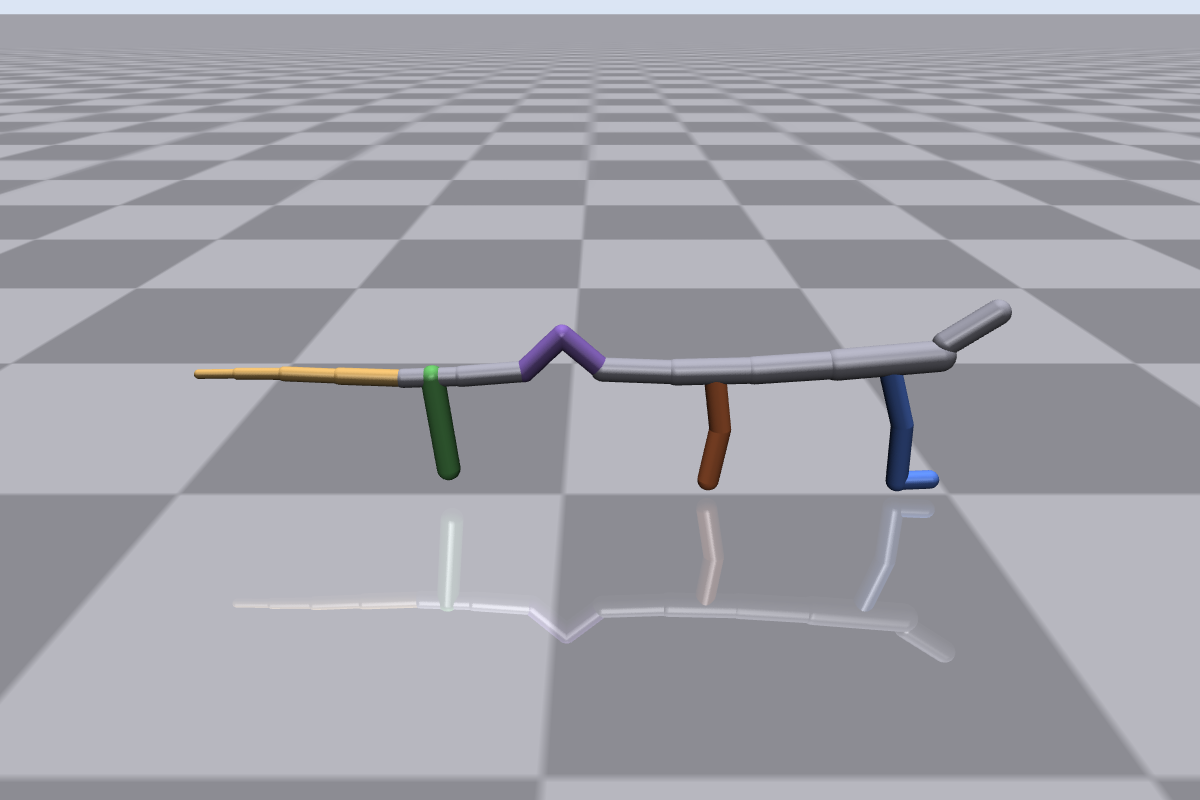}
\caption{Render of Mixed-Morphology-Walker-17x1.}
\label{fig:render-mmw}
\end{figure}

\paragraph{Mixed-Morphology-Walker-17x1.} Eleven segments carrying seven
distinct joint archetypes: a three-joint foreleg (thigh/shin/foot), a two-joint
mid leg, six graded spine hinges, a triangular spine arch with an actuated apex
hinge (a non-contact ``keystone'' agent), a one-joint peg leg, and a
four-segment tail, for $17$ single-joint agents in total. Unlike
GradientCentipede, the agents differ \emph{structurally}, not merely in scale.

\begin{figure}[H]
\centering
\includegraphics[width=\linewidth]{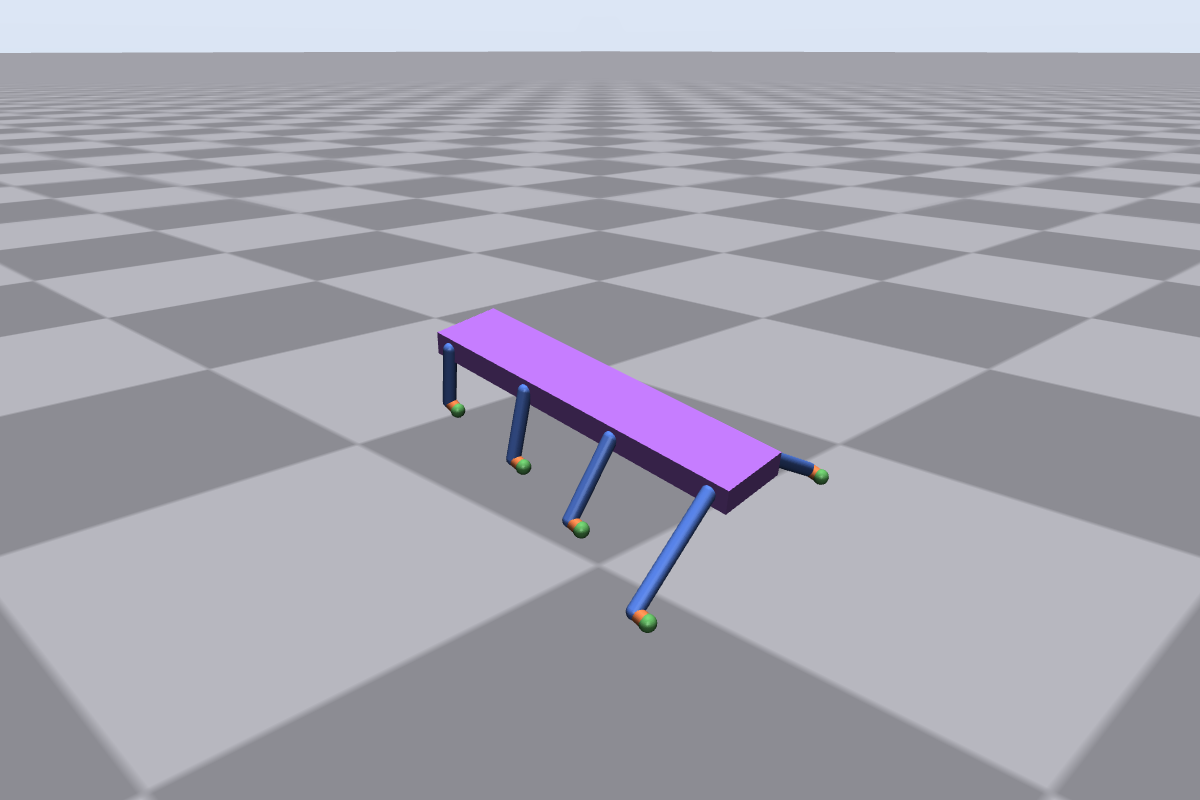}
\caption{Render of FootedStrider-16x1.}
\label{fig:render-footedstrider}
\end{figure}

\paragraph{FootedStrider-16x1.} A rigid rectangular torso lined with four
left/right leg pairs (eight legs), each a stick leg with two actuated joints, a
fore-aft thrust hip and a foot/ankle, for $16$ single-joint agents. It runs on
Ant-v5 locomotion mechanics (forward-$x$ reward, lateral-velocity penalty, no
termination). Two crossed strength gradients run front-to-back: the front legs are
splayed outward ($55^{\circ}$) with a strong hip and weak foot, while the back legs
stand vertical with a weak hip and strong foot, so the body is hip-powered at the
front and foot-powered at the back.

\begin{figure}[H]
\centering
\includegraphics[width=\linewidth]{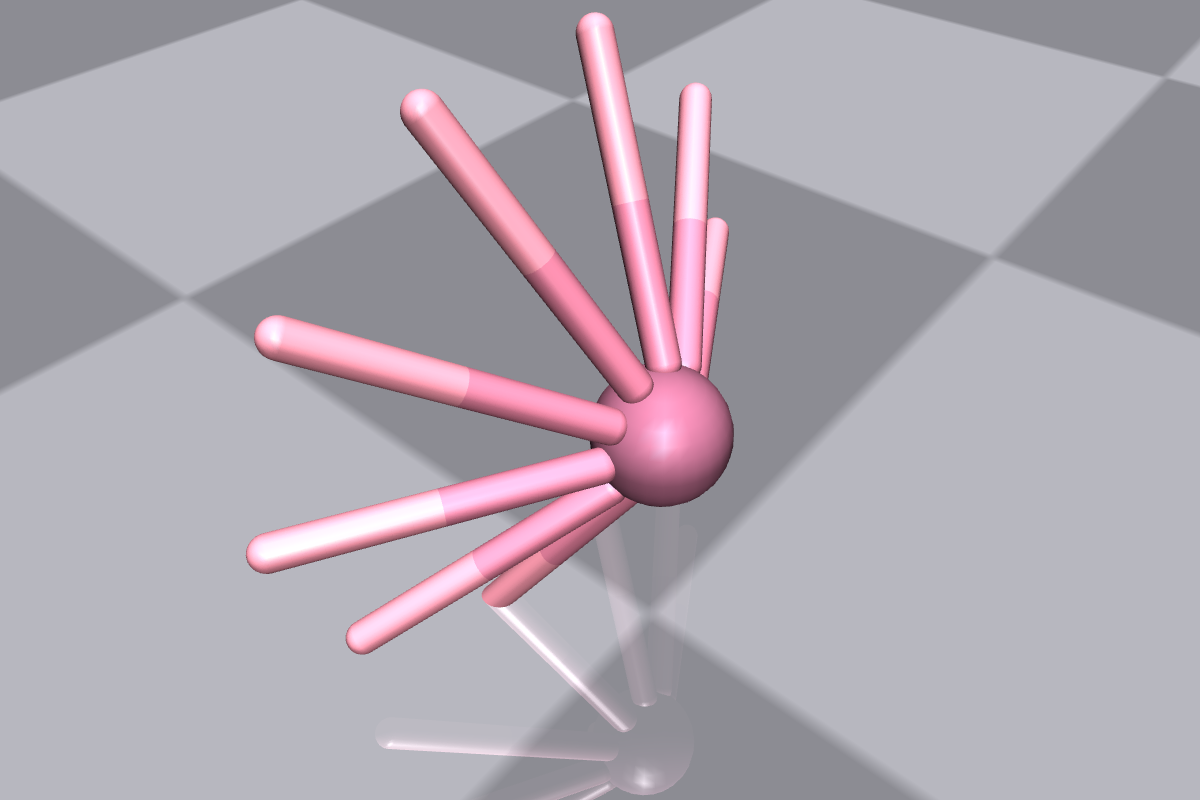}
\caption{Render of Squid-20x1.}
\label{fig:render-squid}
\end{figure}

\paragraph{Squid-20x1.} A fluid swimmer with ten identical two-joint tentacles
radiating from a central hub, one agent per joint, for $20$ single-joint agents
running on swimmer physics (weightless, fluid drag; forward-$x$ reward). Its reward
is shaped to avoid the freeze trap that ruled out ManySegmentSwimmer: the forward
term rewards only positive velocity, so the backward recovery stroke is neither
rewarded nor penalized, and a small stillness penalty removes the do-nothing
attractor.

\section{Baseline Parameter-Sharing Strategies}
\label{app:baselines}

Every strategy is implemented as a replacement for the per-agent actor MLP,
while the centralized critic and every MATD3 hyperparameter in
\Cref{tab:matd3-hparams} are held fixed across strategies, so a comparison
isolates the sharing mechanism.

\begin{table}[t]
\centering
\footnotesize
\caption{Baseline strategy hyperparameters}
\label{tab:baseline-hparams}
\begin{tabular}{@{}l p{0.40\columnwidth} p{0.26\columnwidth}@{}}
\toprule
Strategy & Hyperparameter & Value \\
\midrule
FuPS & --- & --- \\
NoPS & --- & --- \\
\midrule
SePS & pre-training steps        & 5000 \\
     & clusters $K$              & 0 (auto, Davies--Bouldin) \\
     & latent width $z$          & 10 \\
     & KL weight                 & $1\times10^{-4}$ \\
     & VAE learning rate         & $3\times10^{-4}$ \\
     & VAE epochs / batch        & 10 / 128 \\
     & reconstruction target     & \texttt{next\_obs} \\
\midrule
Kaleidoscope & diversity coefficient     & 0.1 (adaptive) \\
     & diversity EMA window      & 100 updates \\
     & threshold init scale/bias & 5.0 / 5.0 \\
     & threshold reset scale/bias& 5.0 / 5.0 \\
     & weighted masks            & true \\
     & reset interval / ratio    & $10^{6}$ steps / 0.5 \\
\midrule
GradPS & branches $K$            & 3 \\
     & checkpoint interval       & 10{,}000 env steps \\
     & gradient window $T$       & 20 checkpoints \\
     & open efficiency fraction  & 0.5 \\
     & reset probability         & 0.0 (merge path off) \\
     & merge learning rate       & 0.0 \\
\midrule
Prism & common spectrum ratio    & 0.5 \\
     & orthogonality coefficient & 0.01 \\
     & diversity coefficient     & 0.1 \\
     & threshold init            & $-4.0$ \\
\bottomrule
\end{tabular}
\end{table}

\begin{table*}[t]
\centering
\small
\caption{\shatternet hyperparameters.}
\label{tab:shatternet-hparams}
\begin{tabular}{@{}llll@{}}
\toprule
Symbol & Meaning & Config field & Value \\
\midrule
$k$        & $C$-score scale         & \texttt{conv\_scale\_k}        & $10^{7}$ \\
$T_C$      & parameter-change lag    & \texttt{conv\_lag\_steps}      & $150{,}000$ \\
$W_C$      & $C$-score EMA window    & \texttt{conv\_ema\_window}     & 5 \\
$T_{cp}$   & split checkpoint period & \texttt{split\_interval\_steps}& $50{,}000$ \\
$W_A$      & ANC EMA window          & \texttt{dissent\_ema\_window}  & 200 \\
---        & ANC update frequency    & \texttt{dissent\_update\_freq} & 1 \\
$f$        & gradient-magnitude floor& \texttt{dissent\_gate\_floor}  & $10^{-6}$ \\
$\epsilon$ & cosine guard            & \texttt{dissent\_eps}          & $10^{-8}$ \\
$C_s$      & split-start score       & \texttt{split.start\_score}    & 10.0 \\
$C_e$      & split-end score         & \texttt{split.end\_score}      & 4.0 \\
$R$        & max \% of each agent's decoder neurons split per checkpoint & \texttt{split.rate\_frac} & 0.05 (5\%) \\
$P_{\max}$  & split cap               & \texttt{split.cap}             & 1.0 (100\%) \\
\bottomrule
\end{tabular}
\end{table*}

\paragraph{Provenance of the baseline defaults.} When reimplementing each
strategy we referenced its original source for both mechanism and defaults.
SePS's values are the SePS repository's own configuration defaults;
Kaleidoscope's are taken from its tuned MaMuJoCo configuration files; GradPS's
follow its repository's tuned settings. Prism has no public code, so its three
reported MaMuJoCo values (common ratio, orthogonality, diversity)
$=(0.5, 0.01, 0.1)$ are taken from the paper's experiments section, while
\texttt{threshold\_init} is our own choice (the paper does not report it) ---
negative, so agents begin fully tied. GradPS was never applied to MaMuJoCo (it
was designed for discrete-action, value-based MARL benchmarks), so using
hyperparameters tuned to those discrete benchmarks may have hindered its
performance in our continuous-control tests. \Cref{tab:baseline-hparams} gives the hyperparameters we used for each baseline.

\section{\shatternet Hyperparameters}
\label{app:shatternet-hparams}

\Cref{tab:shatternet-hparams} gives the \shatternet configuration used for every
reported run. The splitting strategy is dissent-scale rate-gated throughout: a
still-shared agent--neuron pair is eligible to split when its ANC score exceeds
the threshold
\[
\mathrm{thr}(C) \;=\; \mathrm{clip}\!\left(\frac{C - C_e}{C_s - C_e},\, 0,\, 1\right),
\]
and at most $R$, a percentage of each agent's decoder neurons, may split per
checkpoint, highest ANC first. We use $R = 5\%$; the rate ablation in
\Cref{fig:ablation} shows performance is largely insensitive to this choice across the range we tested.

\subsection{Implementation details}

\paragraph{Consensus enforcement.} Between the actor backward pass and the
optimizer step, the gradients of every still-shared neuron are replaced by their
mean over the agents still sharing it, so those agents receive an identical
update and stay bit-identical (their Adam state is identical too, having seen an
identical gradient history). A split therefore causes no behavioral
discontinuity: the agent's private copy already equals the shared value at the
moment it is created. This is why \shatternet requires a joint actor backward
(D8 in \Cref{tab:fidelity}); per-agent optimizer steps would silently desynchronize
the tied rows' optimizer state.

\paragraph{Progress signal.} $C$ is computed over the fan-in parameters of
exactly the \emph{still-shared} agent--neuron pairs of the actor. The full
parameter vector is snapshotted with a fixed layout so that earlier snapshots
remain positionally comparable regardless of which neurons have split in
between; the shared mask is applied at score time. Once every the maximum number of neurons has split,
the score retires.

\paragraph{Structural-conflict guards on the first layer.} Two groups of input
coordinates are zeroed before the cross-agent cosine is taken, because disjoint
per-agent support reads as disagreement that is input geometry rather than
policy conflict: (i) the zero-padded observation tail on heterogeneous
configurations, where an agent's padding has structurally zero gradient; and
(ii) the one-hot identity block when an identity channel is enabled, where
agent $k$'s entire first-layer identity gradient lives in column $k$ alone,
making any two agents' cosine exactly $0$. This is a fixed $0.5$ ANC contribution per
neuron that would bias the policy toward splitting first-layer neurons first.

\section{Reproducibility}

\paragraph{Provenance capture.} Every reported result is recorded in our codebase with a corresponding provenance JSON file. This file records the hyperparameters used in each run and the git SHA of the commit used where these results were produced, allowing for explicit result provenance and reproducibility.

\paragraph{Code and data release.} Code and data is currently private, but will be made publicly available on Github shortly.

\end{document}